\pdfoutput=1
\PassOptionsToPackage{table}{xcolor}
\documentclass[sigconf,nonacm]{acmart}
\AtBeginDocument{%
  }

\usepackage{booktabs}
\usepackage{graphicx}
\usepackage{xcolor}

\setcopyright{none}
\renewcommand\footnotetextcopyrightpermission[1]{}

\newcommand{\Ncollected}{75}
\newcommand{\Nfinal}{68}
\newcommand{\Ntarget}{100}
\newcommand{\Nexpert}{11}
\newcommand{\medianDuration}{35}

\begin{document}

\title[Comparing Symbolic Representations of Robot Behavior]{Comparing Symbolic Representations of Robot Behavior: A Situation Awareness Study with Verified Information Equivalence}

\author{Pulkit Verma}
\affiliation{%
  \institution{IIT Madras}
  \city{Chennai}
  \state{TN}
  \country{India}}
\email{pulkitv@cse.iitm.ac.in}

\author{Anirudh Voruganti}
\affiliation{%
  \institution{IIT Madras}
  \city{Chennai}
  \state{TN}
  \country{India}}
\email{cs25m010@smail.iitm.ac.in}

\author{Shivanshu Vishwakarma}
\authornote{Work done while interning at IIT Madras.}
\affiliation{%
  \institution{IIIT Naya Raipur}
  \city{Naya Raipur}
  \state{CG}
  \country{India}}
\email{shivanshu23102@iiitnr.edu.in}

\author{Aishetri Das}
\affiliation{%
  \institution{IIT Madras}
  \city{Chennai}
  \state{TN}
  \country{India}}
\email{23f2004900@ds.study.iitm.ac.in}

\author{Julie A. Shah}
\affiliation{%
  \institution{MIT CSAIL}
  \city{Cambridge}
  \state{MA}
  \country{USA}}
\email{julie\_a\_shah@csail.mit.edu}

\renewcommand{\shortauthors}{Verma, Voruganti, Vishwakarma, Das, and Shah}

\begin{abstract}
Robots that plan and act must often explain themselves to people who did not build them. Finite state machines, decision trees, temporal logic, and planning languages are all defended as human readable, but the defenses rest on properties of the notation rather than on measurements of what people understand, and the few empirical results evaluate a single formalism against raw behavior. A designer choosing between them has little to work from. We report a between-subjects study in which 68 participants each saw one of five displays beside the same robot execution, namely PDDL, LTL, a decision tree, a finite state machine, or a no-notation baseline, with every probe item checked against an equivalence matrix confirming that the fact it targets is encoded in all four notations. Using freeze probes we measure situation awareness at the levels of perception, comprehension, and projection, together with workload, trust, and perceived utility. Our results show that the notations did not consistently produce detectable improvements over the baseline under the tested conditions. We detected no improvement at comprehension. At projection, the decision tree and PDDL each scored above the baseline, but only the tree's contrast survives the pre-registered correction, and our sample does not separate the two. Panel length does not explain this comparison, as the baseline carries no notation panel and still trails both at projection. The ordering among the four notations did not reverse across the levels, but it tracks how much text each panel carries, so we report it rather than claim it. These results describe four specific displays read by novices in one short task, and encoding the same information in every display does not make it equally easy to find.
\end{abstract}



\maketitle

\section{Introduction}

Robots that plan and act over extended horizons are increasingly deployed
alongside people who did not build them and cannot inspect their internals.
Such users face a recurring problem, namely working out what the robot just did,
why it did it, and what it will do next, while the task is still running. E.g.,
consider a nurse sharing a corridor with a delivery robot that stops short of a
doorway. Should she wait, step aside, or intervene? Answering that requires a
model of the robot's decision-making \cite{verma2025developing}, and the robot's internal representation is
rarely the one she can read or understand~\cite{rountree2026causal}. When this understanding fails, people intervene at the
wrong moment, over-trust, or stop using the system \cite{sanneman2022situation}.

\begin{figure*}[t]
  \centering
  \includegraphics[width=\textwidth,
    alt={Six cells in two rows on a white ground. The first shows the shared stimulus, namely a robot point of view image, an environment view image, and a world state rail listing four facts with one struck through in red. The remaining five show the notation panel for each condition, namely a nine step PDDL plan, five LTL formulas with plain language glosses, a decision tree of nested yes and no tests, a state machine of labeled ellipses joined by guarded arrows, and an empty panel for the no-notation baseline.}]{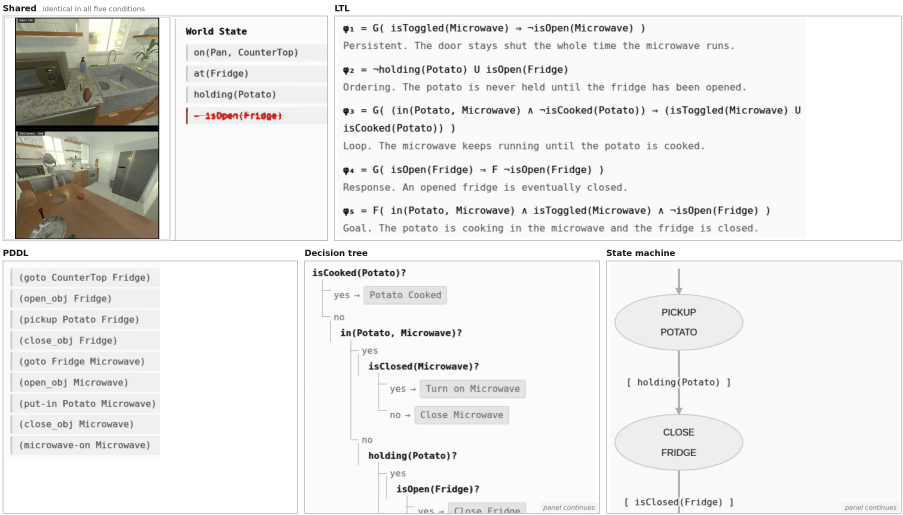}
  \Description{Six cells in two rows on a white ground. The first shows the
  shared stimulus, namely a robot point of view image, an environment view
  image, and a world state rail listing four facts with one struck through in
  red. The remaining five show the notation panel for each condition, namely a
  nine step PDDL plan, five LTL formulas with plain language glosses, a
  decision tree of nested yes and no tests, a state machine of labeled
  ellipses joined by guarded arrows, and an empty panel for the no-notation
  baseline.}
  \caption{The five conditions at the same instant of the same recording. The
  robot views and the world state rail, shown once at top left, are identical in
  every condition. Only the notation panel differs. All panels are reproduced at
  a common scale, so on-screen text size is comparable, and the two taller
  panels are truncated at the cell edge. Panels are shown with light and dark
  inverted for print. Participants saw one condition.}
  \label{fig:conditions}
\end{figure*}

A common response to this issue is to expose the robot's decision making in a symbolic form
\cite{shah2022jedai, karia2025using}.
Finite state machines, decision trees, temporal logics, and planning languages
are all used this way, and each of these is claimed to be human readable
\cite{hammerschmidt2016interpreting, breiman1984classification,Camacho19,
McDermott_1998_PDDL}. These defenses rest on properties of the notation itself,
e.g., whether it admits a graphical rendering or whether its computation can be
traced by hand \cite{verma2025interpretability}. They are not measurements of
what people understand, and the call for a rigorous empirical science of
interpretability \cite{velez2017towards} remains largely unanswered for this
class of representations.

The empirical evidence that exists for any of these claims is fragmented. Studies of signal temporal logic show
that even expert users misread formulas they are able to write
\cite{siu2023stl, hurley2024stl}. Work on PDDL representations shows that
high-level capability descriptions support reasoning better than low-level
traces \cite{verma2022discovering}. Each of these evaluates one formalism
against raw behavior or against no explanation. For the cases where different representations
are compared, they differ in what they encode, which confounds notation with
content, and the terms involved are used loosely
\cite{chakraborti2019explicability, ijcai2021p625}.

As a result, a designer deciding what to put on a robot's interface has little
to work from. How would they determine whether a notation is worth showing in place of a plain list of the facts that are currently true, and for which kind of
question? The second part of this question matters because a representation that helps
with one kind of question may not help with another.
E.g., a recent HRI study of teleoperation interfaces found that the better
interface reversed with the motion primitive that dominated the task
\cite{aoki2026teleoperation}. We use situation awareness to separate these kinds of questions. It distinguishes perception of what happened, comprehension of why it
happened, and projection of what comes next
\cite{endsley1995toward, sanneman2022situation}, it has been used to evaluate
explanation support for a collaborative agent \cite{paleja2021utility}, and it
is measured objectively, not by how useful a display felt.

\enlargethispage{1\baselineskip}
This paper presents a controlled comparison of four symbolic representations of
the same robot behavior, with each probed fact verified to be encoded in all
four notations. It addresses three research questions:

\begin{itemize}
  \item[\textbf{RQ1}] Does the symbolic representation affect situation
  awareness, and does the ranking of representations change across the levels of
  perception, comprehension, and projection?
  \item[\textbf{RQ2}] Does any representation convey more awareness than a
  shared display of current facts alone?
  \item[\textbf{RQ3}] What does that awareness cost, in subjective workload,
  trust, and perceived utility?
\end{itemize}

We address these questions using a between-subjects study in which each
participant sees one of five displays (Fig.~\ref{fig:conditions}) beside the
same pre-recorded robot execution, which removes the timing and execution
variation a live robot would introduce \cite{viswanath2026proactive}. Four
displays show a notation and the fifth shows none. We include this baseline because, without it, four notations scoring alike could mean either that all four work
equally well or that none adds anything to the shared panel of facts, and these
carry opposite implications for a designer. To keep the comparison fair, we
wrote the probe items before finalizing the encodings, checked each item against
a matrix recording where its targeted fact appears in each notation
(Sec.~\ref{sec:design}), and matched the tutorials in structure and length. Note
that this equates what each display encodes and not what it costs to find. The
panels also differ in length (Tab.~\ref{tab:participants}). We return to both in
Sec.~\ref{sec:limitations}.

\enlargethispage{1\baselineskip}
\noindent \textbf{Main contributions} This paper presents (i) to our knowledge, the first
controlled comparison of PDDL, LTL, decision trees, and finite state machines as
interfaces for human situation awareness of robot behavior, under an explicit
information equivalence constraint and against a no-notation baseline; (ii) a
reusable protocol for such comparisons, comprising the equivalence matrix, the
matched-training procedure, and a retention rule that keeps participants who
fail a comprehension check; and (iii) empirical evidence that these notations
did not consistently produce detectable improvements over the baseline under the
tested conditions: we detected none at comprehension, while at projection the
decision tree and PDDL showed comparable benefits that our sample cannot
separate. The study was pre-registered, follows the RUSH checklist for user
studies in human-robot interaction \cite{chandra2026rush}, and we release the
stimuli, instrument, data, and analysis code.

\section{Related Work}

\subsection{Symbolic representations and their claims}

\noindent \textbf{Finite state machines} represent behavior as named states with guarded
transitions. Four properties are credited with making them interpretable, namely
rendering as a cyclic directed graph, computation a person can verify by hand, a
generative character supporting property queries, and long practical use
\cite{hammerschmidt2016interpreting, verma2025interpretability}. The standard objection is state explosion,
which has not been tested against human readers at a fixed task size.

\noindent \textbf{Decision trees} express a reactive policy as a hierarchy of tests with
actions at the leaves \cite{breiman1984classification}, and are treated as the canonical
interpretable model \cite{verma2025interpretability, rudin2019stop,
letham2015interpretable}. The readability of such trees is usually assumed and has rarely been measured. The claim is also qualified by depth, since a
shallow tree is readable and a deep one is not
\cite{christoph2020interpretable, rudin2022interpretable}, and trees built for
sequential control hold depth small for that reason
\cite{mlrv108silva20a, COSTA2024104057}, but ``shallow'' is not defined empirically.

\noindent \textbf{Temporal logics} such as Linear Temporal Logic (LTL) describe permitted behavior over time
rather than prescribing actions, and gain precision at a cost in readability.
Work on learning temporal specifications treats the resulting formulas as
interpretable artifacts for people to read \cite{Camacho19, roy2023learning}. The cost has been measured for signal temporal logic, where users misread formulas
they are able to author, even when asked to show their reasoning \cite{siu2023stl, hurley2024stl}.

\noindent \textbf{Planning languages} such as Planning Domain Definition Language (PDDL) \cite{McDermott_1998_PDDL} separate
actions, preconditions, effects, and goals, and this modularity is the usual
basis for the interpretability claim \cite{verma2021asking}. A line of work
learns such models for black-box agents by querying them
\cite{verma2021asking, nayyar2022differential, verma2023capability} or from raw
data \cite{shah2024from}, and states the claim explicitly:
the learned model is expressed in a vocabulary the user already holds.
High-level capabilities also support reasoning better than low-level traces
\cite{verma2022discovering}. These approaches produce a PDDL-like artifact of
the kind our PDDL condition shows, so measuring how well people read it bears
directly on the claim.

These four notations differ only in form and not in content. E.g., the constraint
that a dirty pan is never placed on the stove burner is a precondition of
\texttt{put-on} in PDDL, the formula $\mathbf{G}(\,\texttt{isDirty(Pan)}$
$\Rightarrow \lnot\,\texttt{on(Pan, StoveBurner)}\,)$ in LTL, a test node in the
tree, and a guard on a transition in the machine (row H3 of
Tab.~\ref{tab:equiv}). Comparing notations is meaningful only if content is held fixed while form
varies, and our design enforces this.

\subsection{Measuring explanation quality}

Researchers often measure explanation quality by preference or by self-reported
understanding. Neither measures what a person can do with the
explanation, and work on policy explanations for sequential decision-making
reports precisely this gap between what users like and what helps them
\cite{tambwekar2024towards}. The SAFE-AI framework instead grounds quality in situation
awareness \cite{sanneman2022situation}, which is conventionally measured by
freezing a task and probing what the person knows at that instant
\cite{endsley1988sagat}. Freezing avoids the reconstruction problem of asking
afterwards, but interrupts the task.

Studies usually report workload and trust alongside understanding. NASA-TLX is the
standard instrument for workload \cite{hart1988tlx}, and its aggregate can hide
subscale movements in opposite directions \cite{aoki2026teleoperation}.
Understanding and workload can also trade against each other
\cite{sanneman2024bottleneck, sanneman2022reward}. For trust, we use a scale
developed for trust in explanations, since the object of trust here is the
display and not the robot.

\subsection{Human-factors evaluation of explanations}

Several researchers have evaluated explanation formats with human readers, and
this work is the closest precedent for our study. Paleja et al.
\cite{paleja2021utility} use the same three levels of situation awareness and
report that a decision tree display gave higher comprehension than a plain
status display, that novices gained from the support while experts lost, and
that richer displays produced information overload. Tambwekar and Gombolay
\cite{tambwekar2024towards, tambwekar2023design} compare trees, language, and
programs as policy explanations, and report that participants rated language
most usable while predicting agent behavior best from trees. Explanation alone
does not move trust or compliance \cite{silva2023explainable}, and more
explainable displays can disrupt expert decision making
\cite{silva2024balancing, gombolay2024neurology}. Outside HRI, rule-based
explanations helped system understanding only slightly
\cite{vanderwaa2021evaluating}, and studies of agent transparency report the
same split between what a display is felt to provide and what it measurably
provides \cite{ezenyilimba2023transparency, vandemerwe2024transparency}. Thus,
subjective and objective measures can disagree, so both are worth collecting,
and a condition showing no explanation is needed to tell a real gain from a felt
one.

\noindent\textbf{What is missing? \hspace{0.1in}}
In the human-factors work above, the formats compared differ in what they encode, so a difference can come from the content rather than the notation. To the best of our knowledge, no prior work compares symbolic notations encoding verifiably identical content, against a common baseline, with an objective measure of understanding.

\section{Study Design}
\label{sec:design}

\subsection{Conditions}

We use five conditions, allocated between subjects and shown in
Fig.~\ref{fig:conditions}. Four show a symbolic representation beside the
video. The fifth shows only the world state panel, which lists every fact
currently true and marks facts added and removed at each step. That panel
appears in all five conditions, so the baseline isolates the contribution of the
notation rather than of having a display at all.

Tab.~\ref{tab:participants} reports what each panel adds beside the state panel,
alongside the composition of the group that saw it. Element counts differ
because the notations are not interchangeable in form, e.g., a state machine
needs states and transitions where a logic needs formulas. On-screen character count is the quantity that bears on
reading effort, and Tab.~\ref{tab:participants} reports it panel by panel. These counts are not equal, and we discuss the consequences in Sec.~\ref{sec:limitations}.

\begin{table}[t]
\caption{The 5 conditions and the participants who saw them. Every condition
also shows the world state panel, a further 112 characters, so the second column
gives only what is added beside it. Character counts are taken from the frame in
which each panel shows the most text, so they are maxima and not averages over
the session. Familiarity is the self-reported rating for the
assigned notation, measured before assignment, from 1 for never heard of it to
5 for use it regularly.}
\Description{Table listing the five conditions with the notation panel each
adds beside the shared state panel, its size in elements, the approximate
on-screen character count, the number of participants, the number of women, and
the mean prior familiarity with the assigned notation.}
\label{tab:participants}
\small
\setlength{\tabcolsep}{4pt}
\rowcolors{2}{white}{gray!13}
\begin{tabular}{@{}llrrrr@{}}
\toprule
Condition & Notation panel & Chars & $n$ & Women & Famil. \\
\midrule
PDDL     & 9 actions  & 194 & 15 & 3 & 1.73 \\
LTL      & 5 formulas & 615 & 14 & 2 & 1.77 \\
Tree     & 9 nodes    & 353 & 14 & 3 & 2.79 \\
FSM      & 11 states  & 387 & 13 & 4 & 2.85 \\
Baseline & none       &   0 & 12 & 2 & n/a  \\
\midrule
Total    &            &     & 68 & 14 &     \\
\bottomrule
\end{tabular}
\end{table}

\subsection{Task}

\begin{figure}[t]
  \centering
  \includegraphics[width=\columnwidth,
    alt={Timeline of the thirteen robot actions across two segments, with the two freeze points marked by dashed vertical lines, and three structural features annotated beneath, namely a constraint requiring the microwave door to stay shut while running, a loop that runs until the potato is cooked, and a branch on whether the pan is dirty that diverts the robot to the sink.}]{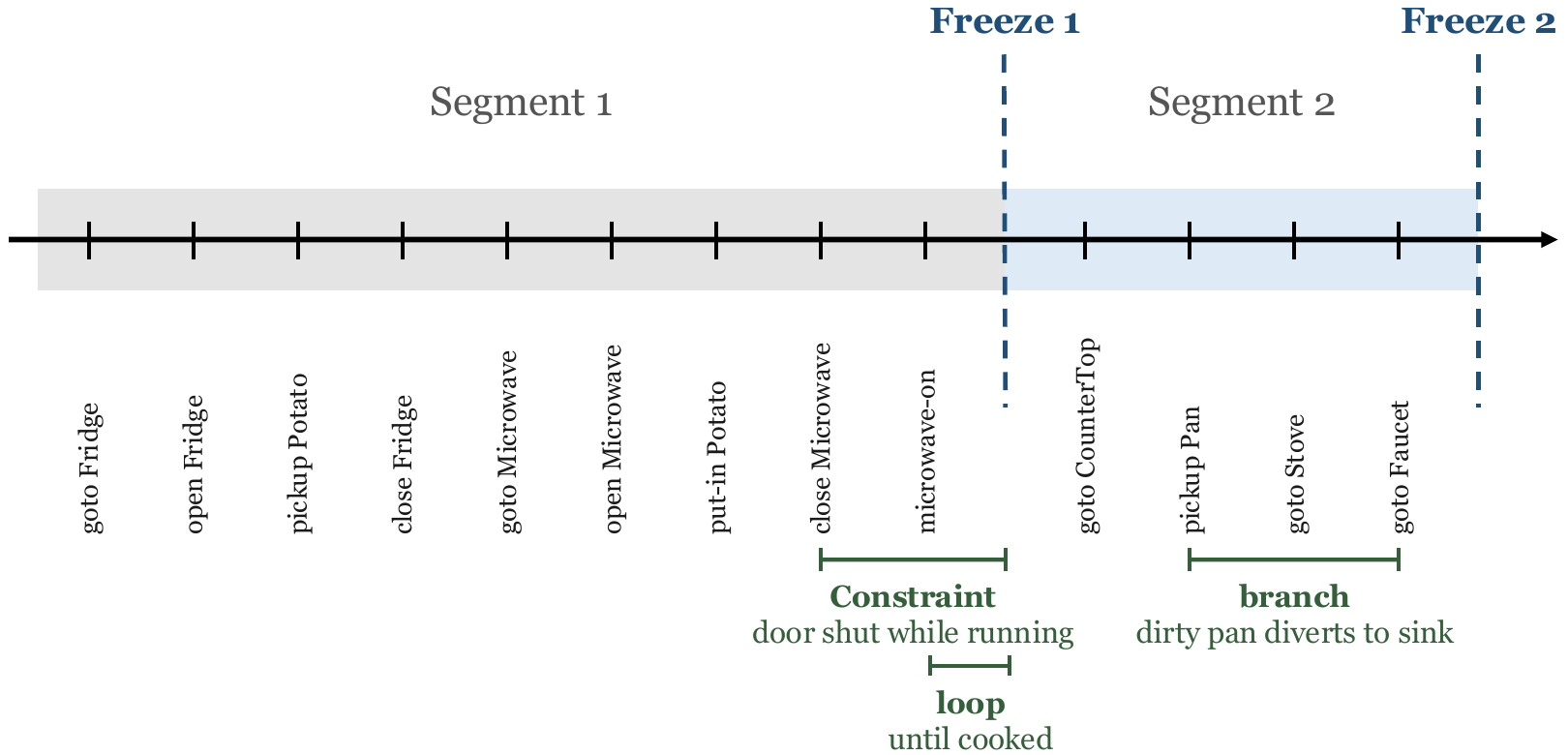}
  \Description{Timeline of the thirteen robot actions across two segments, with
  the two freeze points marked by dashed vertical lines, and three structural
  features annotated beneath, namely a constraint requiring the microwave door
  to stay shut while running, a loop that runs until the potato is cooked, and
  a branch on whether the pan is dirty that diverts the robot to the sink.}
  \caption{The scenario with two segments, each followed by a measurement pause at
  which the video and the panel are removed. The three structural features are
  annotated beneath the timeline.}
  \label{fig:scenario}
\end{figure}

The robot must put a cooked potato into a pan on a stove burner in a simulated
kitchen. The scenario exercises three structural features: (i) a conditional
branch, as the route depends on whether the pan is dirty, and a dirty pan must
be washed at the sink before it can be placed on the burner; (ii) a repeated
action, as the microwave runs until the potato is cooked; and (iii) a gating
constraint, as the microwave may run only while its door is shut.  A strictly linear task would be the native shape
of a plan and would advantage PDDL by construction, reducing the tree to a list
and the machine to a sequence diagram. Designing the environment so that the
behavior to be understood is actually exercised follows earlier work on
constructing settings conducive to interpretable robot behavior
\cite{kulkarni2020designing}.
Execution is split into two segments, shown in Fig.~\ref{fig:scenario}. A
measurement pause follows each, at which the video and the panel are removed
from the screen.

\subsection{Operationalizing situation awareness}
\label{sec:sa}

We use the three levels of situation awareness
\cite{endsley1995toward, endsley1988sagat, sanneman2022situation} and probe each with four
multiple-choice items, two at each measurement pause. \emph{Perception} items
ask about the current state, e.g., ``At the moment the video stopped, where was
the robot?'' (F1). \emph{Comprehension} items ask why the robot acted as it did,
e.g., ``The robot carried the pan towards the stove, then went to the sink
instead of putting it down. Why?'' (H3). \emph{Projection} items ask what the
robot will do next or would have done otherwise, e.g., ``Suppose the pan had
been clean when the robot picked it up. What would have been different?'' (H6).
Projection includes such counterfactuals because contrastive and causal
questions test whether a person has understood a policy rather than memorized a
trace \cite{madumal2020explainable}.

We use freeze probes for three reasons: (i) they measure what a participant can
do with a display, not what they say about it
\cite{tambwekar2024towards}; (ii) asking at a known instant avoids the
problem of reconstructing after the task \cite{endsley1988sagat}; and
(iii) video and panel are removed at each pause, so an answer cannot be
read off the screen. The three-level structure is assumed from Situation Awareness Global Assessment Technique (SAGAT) practice
and is not validated here (Sec.~\ref{sec:limitations}).

\subsection{Information equivalence}

Probe items were written before the encodings were finalized. Each was then
checked against the matrix in Tab.~\ref{tab:equiv}, whose rows are items and
whose columns are the four notations, recording where the targeted fact is
encoded. Items failing for any notation were removed before collection. One item
was removed under this rule, since it asked what was happening to one object
while the robot acted on another, and neither a state machine nor a decision
tree can represent a concurrent process. The
encodings were then reviewed by people fluent in all four notations, blind to
the hypotheses.

The baseline is exempt from the matrix by construction, since it shows no
notation. Items are expected to be harder there, which is what the baseline
contrasts test.

\begin{table*}[t]
\caption{Information equivalence matrix. Each row is a probe item and each
column records where the fact that item targets is encoded. No cell is empty for
any of the four notations. The four perception items target the same two facts
and share the two rows at the top. The baseline is exempt by construction. The LTL panel is numbered within each segment, so $\varphi_i$ in an F row
(first segment) and $\varphi_i$ in an H row (second segment) are different
formulas.}
\Description{Ten-row table mapping each probe item to the situation
awareness level it measures, the fact it targets, and the element of each of
the four notations in which that fact is encoded.}
\label{tab:equiv}
\small
\rowcolors{2}{gray!13}{white}
\begin{tabular}{@{}llllllll@{}}
\toprule
Item & Lvl & Fact targeted & PDDL & LTL & Tree & FSM & Baseline \\
\midrule
F1, H1 & 1 & agent location & state panel & state panel & state panel & state name & state panel \\
F2, H2 & 1 & object held    & state panel & state panel & state panel & state panel & state panel \\
F3 & 2 & door shut before running  & precondition & $\varphi_1$ & isToggled node & LOAD guard    & not encoded \\
F4 & 2 & fridge opened first       & precondition & $\varphi_2$ & isOpen node    & OPEN guard    & not encoded \\
F5 & 3 & next action               & applicable actions & $\varphi_4$ pending & traversal & transition & not encoded \\
F6 & 3 & counterfactual, cooked    & branch skipped & $\varphi_4$ vacuous & root side & IDLE exit & not encoded \\
H3 & 2 & dirty pan blocks stove    & precondition & $\varphi_1$ & isDirty node & isDirty guard   & not encoded \\
H4 & 2 & co-location to pick up    & plan ordering & $\varphi_2$ & at node     & at guard        & not encoded \\
H5 & 3 & next action               & inference & $\varphi_3$ & isDirty branch  & next state      & not encoded \\
H6 & 3 & counterfactual, clean pan & precondition met & $\varphi_1$ vacuous & isDirty branch & branch skipped & not encoded \\
\bottomrule
\end{tabular}
\end{table*}

\subsection{Display decisions}

We fixed three properties of the display before collecting data. (i) No
condition shows an execution marker, i.e., no plan-step pointer, highlighted
tree path, highlighted current state, or formula status. A current-state marker
is natural for a state machine and has no counterpart in a planning domain, so
showing one would grant the graphical conditions an aid the textual ones cannot
have. (ii) The world state panel is identical everywhere. (iii) The footage is also identical, with the panel composited into the video frame so that rendering cannot
vary with the participant's browser. The LTL panel also carries a plain-language
gloss under each formula, an asymmetry we discuss in
Sec.~\ref{sec:limitations}.

\section{Method}

\subsection{Robot platform and environment}

The robot is a simulated mobile manipulator in AI2-THOR
\cite{kolve2017ai2thor}, operating autonomously from a symbolic plan with no
human input and no Wizard-of-Oz component. It can navigate between named
locations, open and close containers, pick up and place objects, and toggle
appliances. Participants only observed the robot, and footage
was rendered once and reused across conditions.

\subsection{Participants}

We recruited participants through institute mailing lists. Three criteria were
applied, namely that a participant be 18 years of age or older, that they not be
a member of the authors' laboratory, and that they be able to read technical
material in English, which every display requires. We collected \Ncollected{}
sessions against a pre-registered target of \Ntarget{}. Each participant received an honorarium of INR 100, set with the ethics
committee in line with local norms so as not to be an undue inducement.

7 sessions were excluded before analysis, namely 5 that
were not completed, 1 recorded by the experimenter as a technical
failure, and 1 that failed both embedded attention checks. This
leaves \Nfinal{} participants for every analysis reported below.
Tab.~\ref{tab:participants} reports the composition by condition. All participants
were students at IIT Madras and were from India. Gender was self-described
from options that included non-binary and prefer not to disclose, and 14
participants identified as women and 54 as men. Almost all were aged 18 to 24, educational attainment ran from higher
secondary to a master's degree, and 43 studied computing or a related program,
24 another science or engineering discipline, and 1 did not report a program. 52
were very or completely comfortable reading technical material in English and 3
were below moderately comfortable.

Assignment was random within the strata used at recruitment. The expertise
stratum was dropped before analysis for the reason given in
Sec.~\ref{sec:limitations}, and we report the study as unstratified. Following
the practice of checking for early group differences before interpreting
condition effects \cite{carsenti2025raising}, we compared the five conditions on
every variable measured before assignment, including familiarity with each
notation. None of them separated the
conditions (all $p \geq .269$; appendix). We
therefore read the differences in Sec.~\ref{sec:results} as effects of the
assigned display.

\subsection{Ethical approval}

The study design, protocol, consent forms, and honorarium were approved by the
Institutional Ethics Committee of IIT Madras (protocol number IEC/2026/PV-03/01/1937).
Written informed consent was obtained from every participant before any data
were collected. Participants could skip any question and withdraw at any point,
with their data deleted on request. No personally identifying information was
recorded.

\subsection{Procedure}

Sessions ran in person in a shared computer laboratory and took
\medianDuration{} minutes in the median. After consent, participants completed a short
questionnaire covering demographics and prior familiarity with each notation,
measured before condition assignment so that assignment could not influence the
covariate. They then watched a six-minute tutorial teaching their assigned
display, answered five comprehension questions, and watched the two stimulus
segments with a measurement pause after each, and then post-task measures.

The tutorial and the comprehension check use a different instance of the kitchen
from the one the participant later watches, so the check cannot be passed by
recalling the stimulus. 

\subsection{Measures}

Twelve probe items across the two pauses, four per situation awareness level
(Sec.~\ref{sec:sa}), each scored one point, give three subscores from 0 to 4 and
a total from 0 to 12. A non-response and an explicit ``I do not know'' both score zero, since either
indicates the information was unavailable to the participant. Workload uses
NASA-TLX \cite{hart1988tlx}, reported overall and by subscale. Trust uses the
eight-item scale for trust in explanations of Hoffman et al.
\cite{hoffman2018metrics}, with the object of each item changed from the
explainable system in general to the robot and the display beside it, and with
the one negatively worded item reverse scored. Mental effort uses the single
nine-point item of Paas \cite{paas1992training}. Three utility items we wrote
for this study, one per situation awareness level, complete the set. Two
open-ended questions close the session. We release the responses to them with
the data but do not analyze them here, so every result below rests on the
closed-form measures. Two instructed-response
items, one in each measurement pause, carry the exclusion rule, and a session is
excluded on failing both. A third, in the familiarity matrix, was added after
the pre-registration and is not used for exclusion.
The appendix gives every probe item and
every comprehension-check item in full.

\subsection{Analysis}

Subscores are bounded integers from 0 to 4 and are not expected to be normal, so
Kruskal-Wallis~\cite{kruskal1952use} is the primary test with one-way ANOVA~\cite{fisher1925statistical} reported alongside for
comparability with prior work, Holm~\cite{holm1979simple} corrected across the three levels. Where an
omnibus test survives correction, follow-up uses Dunn's test~\cite{dunn1964multiple} with Holm
correction within that level. Effect size for an omnibus test is $\epsilon^2$~\cite{tomczak2014need}.
The level by condition interaction, which is the test of whether the ranking
changes across levels, is evaluated in a mixed model with subscore as the
dependent variable, condition and level as fixed effects with their interaction,
and participant as a random intercept, compared by likelihood ratio against the
additive model. Each notation is contrasted against the baseline at
comprehension and projection using Mann-Whitney $U$~\cite{mann1947test}, Holm corrected within each
family of four, with Cliff's $\delta$~\cite{cliff1993dominance} as the effect size, which suits bounded
ordinal scores better than a standardized mean difference. All tests are two
tailed at $\alpha = 0.05$, and every pre-registered test is reported with an
effect size whether or not it reaches the threshold. The analysis plan and the
frozen instrument were registered before collection. Three departures from that
plan are reported in Sec.~\ref{sec:limitations}.
Analyses were run in Python with SciPy \cite{virtanen2020scipy}, statsmodels \cite{seabold2010statsmodels} for the mixed model, and scikit-posthocs \cite{terpilowski2019scikit} for Dunn's test.

\section{Results}
\label{sec:results}

\subsection{Situation awareness}

\begin{figure}[t]
  \centering
  \includegraphics[width=\columnwidth,
    alt={Three grouped bar panels, one per situation awareness level, each showing mean subscore for the five conditions with 95 percent confidence intervals. Conditions appear in the same order in all three panels. PDDL and the decision tree are highest in every panel and LTL is lowest in every panel.}]{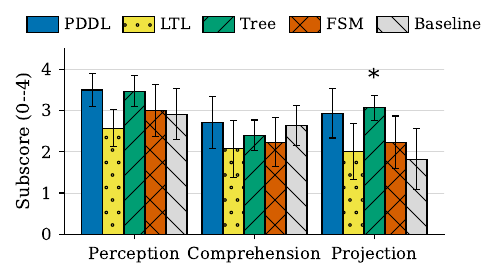}
  \Description{Three grouped bar panels, one per situation awareness level,
  each showing mean subscore for the five conditions with 95 percent confidence
  intervals. Conditions appear in the same order in all three panels. PDDL and
  the decision tree are highest in every panel and LTL is lowest in every
  panel.}
  \caption{Situation awareness subscores (0--4) by condition, with 95 percent confidence intervals. The asterisk marks the one planned contrast that survives correction, and PDDL
at projection carries a comparable effect without one.}
  \label{fig:results}
\end{figure}

We first address RQ1, i.e., whether the display affects situation awareness and
whether the ranking of displays changes across levels.
Fig.~\ref{fig:results} reports subscores by condition and level. The display a
participant saw affected scores at perception ($H = 16.11$,
$p_{\text{Holm}} = .009$, $\epsilon^2 = .19$) and at projection ($H = 15.07$,
$p_{\text{Holm}} = .009$, $\epsilon^2 = .18$), but not at comprehension
($H = 8.06$, $p_{\text{Holm}} = .089$, $\epsilon^2 = .06$), all three Holm
corrected across the levels. The one-way ANOVA agrees in each case, at
$F = 4.17$, $p = .005$ for perception, $F = 2.22$, $p = .077$ for comprehension,
and $F = 4.34$, $p = .004$ for projection. On the total score the effect is
larger than at any single level ($H = 19.63$, $p = .001$, $\epsilon^2 = .25$,
$F = 6.56$, $p < .001$). The
comprehension result is a failure to reach the threshold and not a demonstration
that the five displays are equivalent there, and we treat it as such throughout.

We next report which pairs differ. At perception, the only differences after
Dunn's test with Holm correction are PDDL above LTL ($p = .006$) and the
decision tree above LTL ($p = .011$). At projection, PDDL is above LTL
($p = .041$), and the next closest comparisons are the tree above LTL
($p = .059$), PDDL above the baseline ($p = .062$), and the tree above the
baseline ($p = .081$). For the total score, PDDL and the tree are again above
LTL ($p = .002$ and $p = .005$).

\textit{We pre-registered perception as a manipulation check and expected it to
sit near ceiling, but it did not.} Scores ranged from 2.36 for LTL to 3.47 for
PDDL, and LTL sits below the baseline, although the perception items target
facts listed in the shared state panel. We therefore report perception as an
exploratory result and draw no conclusion about the notations from it.
Sec.~\ref{sec:limitations} discusses why a display-driven artifact does not
explain it.

\textit{We also expected the ordering to change across the levels, but it does
not.} PDDL and the decision tree are ahead at all three levels, then FSM, then
LTL. The likelihood ratio test of the interaction against the additive model is
not significant ($\chi^2(8) = 4.84$, $p = .774$), which is the opposite of the
reversal reported for teleoperation interfaces \cite{aoki2026teleoperation}.
With five conditions by three levels at this sample size the test is not well
placed to detect a moderate interaction, so we read this as a failure to detect
a reversal and not as a demonstration that the ordering is stable.

\subsection{Comparison against the baseline}

We next address RQ2, i.e., whether any notation conveys more awareness than the
shared state panel alone. Tab.~\ref{tab:contrasts} reports the planned contrasts
of each notation against the no-notation baseline.

At comprehension, no notation is detectably above the baseline, and every
interval includes zero. At projection, the decision tree is above the baseline
by 1.17 points on a 0 to 4 scale ($\delta = +0.57$, 95\% CI $[+0.19, +0.90]$),
and PDDL is above it by the same margin ($\delta = +0.53$, $[+0.16, +0.86]$).
LTL and FSM are not detectably different from it. We report the two leading
notations together, as our sample does not separate them: their estimates are
equal, and they differ only in which side of the threshold they fall on under
the pre-registered correction ($p_{\text{Holm}} = .034$ for the tree and $.051$
for PDDL).

This difference depends on the correction scheme. Only the tree's contrast
survives the pre-registered Holm correction within each family of four, and
neither survives a stricter scheme. Holm across both families puts the tree at
$.069$ and PDDL at $.120$, and Bonferroni across both puts them at $.069$ and
$.137$. Correction changes the $p$ value and not the estimate, and the intervals are not adjusted for multiplicity. These results suggest a potentially meaningful
benefit of the two leading notations for projection. They do not establish that
the tree is preferable to PDDL or to the other notations.

These contrasts answer RQ2 more clearly than the ordering among the notations
answers RQ1. We planned no baseline contrast at perception. A notation did not detectably
add to the shared panel at comprehension, which we did not expect.
Only at projection did a notation separate from the baseline.

\begin{table}[t]
\caption{Planned contrasts of each notation against the no-notation baseline, at
comprehension (L2) and projection (L3). Est.\ is the difference in mean subscore
on a 0 to 4 scale, $\delta$ is Cliff's delta, and the interval is a 95 percent
bootstrap interval on $\delta$. $p_{\text{H4}}$ is Holm corrected within each
family of four, which is the pre-registered scheme, and $p_{\text{H8}}$ is Holm
corrected across all eight contrasts.}
\Description{Table of four contrasts per level giving the difference in means,
Cliff's delta, a bootstrap interval on delta, and the p value under two
correction schemes, for each notation against the baseline.}
\label{tab:contrasts}
\small
\setlength{\tabcolsep}{3.5pt}
\rowcolors{2}{gray!13}{white}
\begin{tabular}{@{}llrrrrr@{}}
\toprule
Lvl & Contrast & Est. & $\delta$ & 95\% CI & $p_{\text{H4}}$ & $p_{\text{H8}}$ \\
\midrule
L2 & PDDL & $+0.55$ & $+0.27$ & $[-0.16, +0.66]$ & .711 & 1.000 \\
L2 & LTL  & $-0.61$ & $-0.33$ & $[-0.73, +0.10]$ & .597 & .895 \\
L2 & Tree & $+0.18$ & $+0.04$ & $[-0.40, +0.46]$ & 1.000 & 1.000 \\
L2 & FSM  & $-0.02$ & $-0.02$ & $[-0.47, +0.43]$ & 1.000 & 1.000 \\
L3 & PDDL & $+1.17$ & $+0.53$ & $[+0.16, +0.86]$ & .051 & .120 \\
L3 & LTL  & $-0.05$ & $-0.01$ & $[-0.43, +0.42]$ & .979 & 1.000 \\
L3 & Tree & $+1.17$ & $+0.57$ & $[+0.19, +0.90]$ & \textbf{.034} & .069 \\
L3 & FSM  & $+0.40$ & $+0.21$ & $[-0.25, +0.62]$ & .770 & 1.000 \\
\bottomrule
\end{tabular}
\end{table}

\subsection{Item-level analysis}
\label{sec:items}

We next analyze whether these results depend on individual probe items.
Accuracy varies more across items than the subscores suggest, in two ways. First, F4, which asks why the robot opened the fridge before taking the
potato, is the only item on which both graphical notations fall below the
baseline, at 29 percent for the tree and 38 percent for the FSM against 58
percent for the baseline and 80 percent for PDDL. The fact it targets is a
precondition in PDDL and a node or a guard in the graphical conditions, so a
reader of the latter two has to traverse the structure to recover it. The item satisfies the equivalence rule and we report it, and it is what holds
the decision tree close to the baseline at comprehension, since the tree is above
the baseline on the other three items of that level. Second, the
two next-action items behave differently from each other. On F5 every condition
sits at 53 percent or below and the conditions are indistinguishable, while on H5, the item that follows the branch the notations
encode, they run from 87 and 86 percent for PDDL and the tree down to 43 and 42
for LTL and the baseline. Each level is scored from four items, so we rescored every level on each set of
three (appendix). Every three-item scoring of projection separates
the conditions ($p$ between $.002$ and $.038$, uncorrected), and so does every
scoring of perception. Thus, the projection result is not driven by a single
item. The comprehension result is the one that changes. It goes from $p = .089$ on all four
items to $p = .037$ when F3 is dropped and $p = .553$ when H3 is dropped, and
dropping F4 lifts the tree from $+0.18$ above the baseline to $+0.48$ above it
($p = .094$ before correction). No notation beats the baseline at comprehension
under any of these scorings, but a null that moves this far on the removal of
one item is weak, and the comprehension result should be given the least weight.

Two further checks are reported in the appendix. Low scores in LTL
reflect wrong answers rather than abstentions, and retaining the participants
who missed the comprehension-check criterion does not change the condition
effects.

\subsection{Cost of awareness}

Finally, we address RQ3, i.e., what that awareness costs. Neither the aggregate
NASA-TLX score nor any of its six subscales separated the conditions (aggregate
$H = 3.49$, $p = .479$; every subscale $p > .29$). We had expected subscales to
move in opposite directions and cancel in the aggregate
\cite{aoki2026teleoperation}, but our data do not show this pattern. The largest
gap is on mental demand, where LTL sits at 57.6 and the baseline at 38.2. This gap is in the direction that the probe scores would predict, but it is not
significant.

We also detected no difference in trust in the display ($H = 0.70$, $p = .952$;
means between 3.66 and 3.81 on a 5-point scale), in the three perceived utility
items ($p = .351$, $p = .256$, $p = .364$), or in the mental effort item
($p = .990$). These are undetected differences at this sample size and not
evidence that the displays impose equal cognitive cost. Per-item response
latency would have been a more direct measure of that cost, but the deployed
instrument did not capture it (Sec.~\ref{sec:limitations}).

The baseline group rated their plain state panel as helpful for prediction at
3.83 out of 5 while scoring 1.83 out of 4 on the projection probes, and the
prediction utility rating and the projection subscore are uncorrelated over all
\Nfinal{} participants ($\rho = 0.13$, $p = .286$). Self-reported usefulness and
measured awareness disagree in our data, as prior work on policy explanations
predicts \cite{tambwekar2024towards}, which is the argument for freeze probes
rather than preference.

\section{Discussion}
\label{sec:discussion}

We expected a reversal, with one notation ahead at comprehension and another
ahead at projection, and did not detect one. The most informative comparison was the one against the no-notation baseline,
and it differed by level. We predicted no improvement over the baseline at perception and planned no
contrast there. We did not predict the same at comprehension, but found none.
Only at projection did a notation separate from the baseline. Note that these
are failures to detect a difference and not evidence that the displays are
equivalent. The notations did not consistently produce detectable improvements
under the tested conditions, which is a weaker statement than that they provide
no benefit. The ordering among the four notations, which is what RQ1 asks about,
is reported in Sec.~\ref{sec:results} and qualified in
Sec.~\ref{sec:limitations}, and we do not build on it.

We compare our results with two earlier findings. Paleja et al.
\cite{paleja2021utility} found that a decision tree display raised comprehension
above a status display, where we detect no notation above our state panel at
comprehension. Their status display carried less than our state panel, which
lists every fact currently true and marks each change, so the two results are
compatible if the strength of the baseline decides the comparison. Tambwekar and
Gombolay \cite{tambwekar2024towards} report participants rating language
explanations most usable while performing best with trees, and we detect no
difference in how useful the displays were rated for prediction, while
projection scores for the two leading notations are 1.17 points above the
baseline. This gap has now been observed in two domains, which is a reason not to
treat self-report as a proxy for awareness.

\noindent\textbf{Scope of the findings\hspace{0.1in}}
This study evaluates four displays that instantiate four notations, and a
different rendering of a notation could perform differently. Information
equivalence is also not cognitive accessibility: the matrix records where a fact
is encoded and not what it costs to find. E.g., F4 needs a traversal in the
graphical conditions and none in PDDL, and it is the one item on which both
graphical notations fall below the baseline. Finally, the design measures how
quickly novice readers learn to interpret a display after a short tutorial, and
not how trained operators would use one over extended work.

\noindent\textbf{Projection versus comprehension\hspace{0.1in}}
Note that the state panel encodes none of the facts targeted by the
comprehension and projection items (Tab.~\ref{tab:equiv}), yet a notation was
detectably above it only at projection. A possible explanation is that (i) why
the robot acted can partly be reconstructed from the video and the current facts,
whereas (ii) what it will do next needs the structure that only
a notation shows. However, the comprehension null is sensitive to single items
(Sec.~\ref{sec:items}), so we leave testing this to future work.

\noindent\textbf{Why LTL trailed\hspace{0.1in}}
There are two obvious reasons why LTL might have trailed, namely that our
participants did not know it and that it is hard to read whether or not you know
it. We had expected the first to explain part of the disadvantage, but LTL
was not in fact the least familiar notation. Familiarity with the assigned
notation was 1.77 for LTL and 1.73 for PDDL, so PDDL was the least familiar and
yet was not behind any notation at any level, and the tree and FSM were rated alike yet
finished on opposite sides of the middle. That leaves the second reason, which prior work supports since trained
users misread formulas they are themselves able to author \cite{siu2023stl,
hurley2024stl}, and panel density. We cannot separate those two here, since both
predict the ordering we observe and neither is varied in this design.

\enlargethispage{1\baselineskip}
\noindent\textbf{Design implications\hspace{0.1in}}
We draw three recommendations for designers. Each is testable, and each is
conditional on the displays, participants, and task we tested.

(i) \emph{Consider a notation for projection rather than for diagnosis.}
Projection is the only level at which a notation was detectably above a plain
state display. If the operator's question is what the robot will do next, a
decision tree or a planning domain is a candidate for the screen space, although
our sample does not separate the two. If the
question is why the robot just did something, we detected no reason to prefer
any of the four over the state panel alone.

(ii) \emph{Do not treat a shared state display as neutral.} No notation
detectably improved on our baseline at comprehension, and two of the four did
not at projection. A list of current facts may be a stronger baseline than the
interpretability literature assumes, and any notation layered on top of one
should be measured against it rather than against no display.

(iii) \emph{Do not rely on self-reported usefulness.} Ratings of usefulness for
prediction did not differ detectably across the five displays, including the
baseline group, whose projection scores were well below those of the two leading
notations. A preference study on these displays would have concluded that the
choice does not matter. Adapting the display to the reader
\cite{silva2024balancing} is a natural next step.

These recommendations are drawn from displays without an execution marker. Its
absence most plausibly disadvantaged the conditions normally shown with a
current-state indicator, i.e., the state machine and the decision tree, so an
interface built on them may convey more than we measured.

\section{Limitations}
\label{sec:limitations}

\noindent \textbf{Sample and multiplicity.} We collected \Ncollected{} sessions
against a pre-registered target of \Ntarget{} and analyzed \Nfinal{}, with cell
sizes from 12 to 15. The omnibus effects are moderate to large ($\epsilon^2$
between $.18$ and $.25$), but the pairwise comparisons are underpowered. This is
why the two leading projection contrasts fall on different sides of the
threshold despite similar effect sizes, and why neither survives the stricter
correction schemes (Sec.~\ref{sec:results}). Participants came from one institution,
were mostly young adults with technical backgrounds, and were unfamiliar with
all four notations, which limits generalization to trained operators and to less
technical users.

\noindent \textbf{Departures from the analysis plan.} The deployed instrument
did not capture per-item response latency, so RQ3 rests on self-report and we
cannot draw conclusions about processing effort. We also report the study as
unstratified, as only \Nexpert{} of \Nfinal{} participants fell in the expert
stratum. The appendix lists all departures.

\noindent \textbf{Information equivalence is not cognitive accessibility.} The
matrix records where a fact is encoded and not what it costs to find, and F4 is
where that shows up in the scores (Sec.~\ref{sec:discussion}).

\noindent \textbf{Panel density is not equalized.} We intended on-screen
character count as a density control, and Tab.~\ref{tab:participants} shows that
it did not hold. Ranked by these counts, the four notations run PDDL, the
decision tree, the state machine, and LTL, which is also the order in which they
finished, so this design cannot separate density from notation. However, density
alone does not explain the ordering, for two reasons. (i) The baseline carries
no notation panel and still finishes below three of the four notations in total score,
and below the two leading notations at every level. (ii) The rank correlation between character count and
total score is $-1.00$ across the four notations when everything is counted, but
$-0.40$ when only the formal notation is counted,
i.e., without the plain-language glosses that only the LTL panel carries
(appendix). A study that varies panel length within a single
notation would settle this question and is part of our future work.

\noindent \textbf{The measure is sensitive to more than encoded content.}
Perception was pre-registered as a manipulation check, and it instead separated
the conditions on items whose facts sit in a panel every condition shares. The
obvious explanation is that a notation panel competes for attention with the
state panel, but the items do not support it. If that were the mechanism, LTL,
with the longest panel, should be worst and the baseline, with none, should be
best. Instead, LTL beats the baseline on F1, at 86 percent against 75, and the
baseline scores 33 percent on H2 with nothing competing at all. This pattern
fits weakness in individual perception items better than a display-driven
artifact. Such weakness need not be limited to the perception items, so it may also
affect the comprehension and projection contrasts. The three-level structure itself is
assumed from SAGAT practice and is not validated here.

\noindent \textbf{Realism traded for comparability.} No condition showed an
execution marker, though a deployed system plausibly would
(Sec.~\ref{sec:discussion}). The study therefore measures what a notation
conveys to a novice after a short tutorial, not what it
could convey to a trained operator.

\noindent \textbf{One task at one complexity.} These formalisms are claimed to
degrade differently as complexity grows, through state explosion and tree depth.
We cannot assess this with a single scenario, so our findings describe a task of this
size rather than a general ranking.

\enlargethispage{1\baselineskip}
\section{Conclusion}

We presented a controlled comparison of four symbolic representations of
identical robot behavior against a no-notation baseline, under an explicit
information equivalence constraint. Our results showed that the notations did
not consistently produce detectable improvements over the baseline under the
tested conditions. We detected none at comprehension, while at projection the
decision tree and PDDL showed comparable benefits that our sample cannot
separate. The ordering among the notations did not reverse across the levels,
but it cannot be separated from panel length.
Two caveats bound these results. Information equivalence is not cognitive
accessibility, and the study measures how quickly novice readers learn to
interpret four specific displays in one short task, not how trained operators
would use them. For designers, a notation may earn
its place at projection, and a shared list of current facts may be a stronger
default than the interpretability literature assumes. Varying panel length and
rendering within a notation and studying trained operators are promising
directions for future work.

\begin{acks}
This research is supported in part by IIT Madras NFIG project
RF25261603CSNFIG009298.
\end{acks}

\bibliographystyle{ACM-Reference-Format}
\balance
\bibliography{sample-base}

\clearpage
\nobalance
\appendix
\setcounter{table}{0}
\setcounter{figure}{0}
\renewcommand{\thetable}{A\arabic{table}}
\renewcommand{\thefigure}{A\arabic{figure}}

\section{Per-item accuracy}

Tab.~\ref{tab:appitems} gives the percentage of participants in each condition
answering each item correctly. Three cells are worth locating. LTL scores 21
percent on H3, which is the lowest cell in the study. F4 is the only item on
which both graphical notations fall below the baseline. And the baseline scores
33 percent on H2, on a fact listed in a panel it shares with every other
condition. F5 is the hardest item, with no condition above 53 percent, so it does little
to separate the conditions at projection. PDDL is at or above 80 percent on
seven of the twelve items, and LTL on one.

A low score can mean that a participant read the display and got the fact wrong,
or that they knew they could not recover it. The explicit ``I do not know''
option separates the two, and it was taken on 8.9 percent of items in LTL
against 11.1 in PDDL, which does not separate the conditions ($H = 3.33$,
$p = .504$). LTL readers were committing to wrong answers rather than
abstaining, the same pattern reported for readers who can write the formulas
they misread \cite{siu2023stl, hurley2024stl}.

\begin{table}[!htb]
\caption{Accuracy (percent) on each probe item by condition.}
\Description{Twelve-row table giving the percentage of participants in each of
the five conditions who answered each probe item correctly.}
\label{tab:appitems}
\small
\rowcolors{2}{gray!13}{white}
\begin{tabular}{@{}llrrrrr@{}}
\toprule
Item & Lvl & PDDL & LTL & Tree & FSM & Base \\
\midrule
F1 location          & 1 & 73 & 86 & 93 & 77 & 75 \\
F2 holding           & 1 & 93 & 29 & 71 & 85 & 83 \\
H1 location          & 1 & 87 & 64 & 86 & 69 & 83 \\
H2 holding           & 1 & 93 & 57 & 93 & 69 & 33 \\
F3 door shut         & 2 & 53 & 57 & 86 & 77 & 75 \\
F4 open fridge first & 2 & 80 & 43 & 29 & 38 & 58 \\
H3 dirty pan         & 2 & 87 & 21 & 71 & 62 & 50 \\
H4 co-location       & 2 & 60 & 43 & 57 & 46 & 42 \\
F5 next action       & 3 & 53 & 43 & 50 & 38 & 50 \\
F6 counterfactual    & 3 & 67 & 57 & 86 & 46 & 33 \\
H5 next action       & 3 & 87 & 43 & 86 & 69 & 42 \\
H6 counterfactual    & 3 & 93 & 36 & 79 & 69 & 58 \\
\bottomrule
\end{tabular}
\end{table}

\section{Item-level sensitivity}

\begin{table}[!htb]
\caption{Omnibus Kruskal-Wallis for each level, scored on all four items and on
each set of three. Uncorrected $p$ values, since the comparison of interest here
is between scorings rather than between levels.}
\Description{Table giving the Kruskal-Wallis statistic and p value for each
situation awareness level scored on all four of its items and on each subset of
three.}
\label{tab:appleave}
\small
\rowcolors{2}{gray!13}{white}
\begin{tabular}{@{}llrr@{}}
\toprule
Level & Scoring & $H$ & $p$ \\
\midrule
L1 Perception    & all four items & 16.11 & .003 \\
L1               & without F1     & 21.34 & $<$.001 \\
L1               & without F2     & 11.09 & .026 \\
L1               & without H1     & 14.45 & .006 \\
L1               & without H2     & 11.02 & .026 \\
\midrule
L2 Comprehension & all four items &  8.06 & .089 \\
L2               & without F3     & 10.22 & .037 \\
L2               & without F4     &  9.01 & .061 \\
L2               & without H3     &  3.03 & .553 \\
L2               & without H4     &  8.56 & .073 \\
\midrule
L3 Projection    & all four items & 15.07 & .005 \\
L3               & without F5     & 16.85 & .002 \\
L3               & without F6     & 12.67 & .013 \\
L3               & without H5     & 10.14 & .038 \\
L3               & without H6     & 11.37 & .023 \\
\bottomrule
\end{tabular}
\end{table}

Each level is scored from four items, so a single item carries a quarter of the
subscore. Tab.~\ref{tab:appleave} rescores every level on three items at a time
and reports the omnibus for each scoring.

Perception and projection hold. Every three-item scoring of perception separates
the conditions, and so does every three-item scoring of projection.
Comprehension does not hold, and it moves in both directions. Dropping F3 takes
it from $p = .089$ to $p = .037$, and dropping H3 takes it to $p = .553$. The
comprehension null reported in the main text is therefore a null on one particular
set of four items, and it is the level a reader should trust least.

\section{Correction schemes}

The analysis plan specifies Holm correction within each family of four
contrasts, and that is what the main text reports. Tab.~\ref{tab:appcorr} gives the
same eight contrasts uncorrected, under the pre-registered scheme, under Holm
across both families together, and under Bonferroni across both families.

One contrast survives the pre-registered scheme and none survives the stricter
ones. The effect sizes do not move, since correction changes the $p$ value and
nothing else, and the intervals of the two leading projection contrasts are 95 percent
intervals that are not adjusted for multiplicity. The tree's projection contrast moves from $p = .034$ under the pre-registered
scheme to $.069$ under both eight-contrast schemes, and that of PDDL from $.051$
to $.120$ and $.137$. No comprehension contrast falls below $p = .149$ even
uncorrected.

\begin{table}[!htb]
\caption{The eight planned baseline contrasts under four correction schemes.
Est.\ is the difference in mean subscore on a 0 to 4 scale and $\delta$ is
Cliff's delta. Holm/4 is pre-registered.}
\Description{Table of eight contrasts giving the estimate, the uncorrected p
value, three corrected p values under different schemes, and Cliff's delta.}
\label{tab:appcorr}
\small
\setlength{\tabcolsep}{4pt}
\rowcolors{2}{gray!13}{white}
\begin{tabular}{@{}llrrrrrr@{}}
\toprule
Lvl & Contrast & Est. & raw & Holm/4 & Holm/8 & Bonf/8 & $\delta$ \\
\midrule
L2 & PDDL & $+0.55$ & .237 & .711 & 1.000 & 1.000 & $+0.27$ \\
L2 & LTL  & $-0.61$ & .149 & .597 & \phantom{0}.895 & 1.000 & $-0.33$ \\
L2 & Tree & $+0.18$ & .870 & 1.000 & 1.000 & 1.000 & $+0.04$ \\
L2 & FSM  & $-0.02$ & .955 & 1.000 & 1.000 & 1.000 & $-0.02$ \\
L3 & PDDL & $+1.17$ & .017 & \phantom{0}.051 & \phantom{0}.120 & \phantom{0}.137 & $+0.53$ \\
L3 & LTL  & $-0.05$ & .979 & \phantom{0}.979 & 1.000 & 1.000 & $-0.01$ \\
L3 & Tree & $+1.17$ & .009 & \textbf{.034} & \phantom{0}.069 & \phantom{0}.069 & $+0.57$ \\
L3 & FSM  & $+0.40$ & .385 & \phantom{0}.770 & 1.000 & 1.000 & $+0.21$ \\
\bottomrule
\end{tabular}
\end{table}

\section{The retention rule}

Participants who missed the four-out-of-five comprehension criterion continued
regardless, since excluding them would bias the sample toward those who found
their notation easy. 41 of the \Nfinal{} participants met it, and mean
first-attempt scores were 4.07 for PDDL, 4.00 for the tree, 3.62 for FSM, 3.57
for LTL, and 2.83 for the baseline, whose check items are worded for a panel of
facts rather than for a notation.

Two checks support the rule. The check score does not predict probe performance
at any level, with $\rho$ between $.13$ and $.18$ and all $p > .13$, and score
variance does not differ across conditions at Levene $p = .245$, so the retained
participants are not adding variance to particular cells. Entering the check
score as a covariate leaves the condition effects unchanged.

A third analysis is reported here rather than in the main text because it cannot be
interpreted. Restricting to the 41 who met the criterion leaves perception at
$H = 13.17$, $p = .010$, comprehension at $H = 5.87$, $p = .209$, and projection
at $H = 11.89$, $p = .018$. At projection every one of the four notations then
sits above the baseline, at $+1.91$ for PDDL, $+2.09$ for the tree, $+1.50$ for
FSM and $+1.00$ for LTL. That subset has 11 participants in the PDDL and tree
cells and five in the baseline, and the shift comes from the baseline mean
falling rather than from the notations rising. We draw no conclusion from it.

\section{Panel density}

Character counts were taken from the frame in which each panel shows the most
text. Tab.~\ref{tab:appdensity} gives them under two definitions. The first
counts everything in the notation panel. The second counts only the formal
notation, which matters because the LTL panel carries a plain-language gloss
under each formula and no other condition has a comparable layer, so under the
first definition LTL is charged for an interpretive aid the others were not
given.

The ordering the main text reports holds under the first definition and not under
the second, and it holds among the four notations and not across all five
conditions. Density was specified as a control and not as a variable, so all of
this is after the fact and none of it separates density from notation. What it
shows is how much the apparent relationship depends on where the counting stops.

\begin{table}[!htb]
\caption{Panel character counts and their rank correlation with mean subscore.
All counts exclude the world state panel, which adds a further 112 characters in
every condition. Formal counts the notation only, so it excludes the 313
characters of plain-language gloss in the LTL panel.}
\Description{Table giving each condition's panel character count under two
definitions, followed by Spearman rank correlations between count and mean
subscore computed four ways.}
\label{tab:appdensity}
\small
\rowcolors{2}{gray!13}{white}
\begin{tabular}{@{}lrrrrrr@{}}
\toprule
Condition & All & Formal & L1 & L2 & L3 & Total \\
\midrule
PDDL     & 194 & 194 & 3.47 & 2.80 & 3.00 & 9.27 \\
LTL      & 615 & 302 & 2.36 & 1.64 & 1.79 & 5.79 \\
Tree     & 353 & 353 & 3.43 & 2.43 & 3.00 & 8.86 \\
FSM      & 387 & 387 & 3.00 & 2.23 & 2.23 & 7.46 \\
Baseline &   0 &   0 & 2.75 & 2.25 & 1.83 & 6.83 \\
\midrule
\multicolumn{3}{@{}l}{$\rho$, four notations, all} & $-1.00$ & $-1.00$ & $-0.95$ & $-1.00$ \\
\multicolumn{3}{@{}l}{$\rho$, four notations, formal} & $-0.40$ & $-0.40$ & $-0.21$ & $-0.40$ \\
\multicolumn{3}{@{}l}{$\rho$, five conditions, all} & $-0.40$ & $-0.70$ & $-0.36$ & $-0.40$ \\
\multicolumn{3}{@{}l}{$\rho$, five conditions, formal} & $+0.10$ & $-0.30$ & $+0.21$ & $+0.10$ \\
\bottomrule
\end{tabular}
\end{table}

\section{Participants by condition}

Tab.~\ref{tab:appdemo} gives the composition of each cell. Cells hold 12 to 15
participants, with 2 to 4 women in each, and 63 of the \Nfinal{} were aged 18 to
24. Six had taken part in a related study in the previous six months, two each
in the LTL, tree, and baseline conditions. None of the
variables measured before assignment separated the conditions, namely age band
($H = 4.92$, $p = .296$), highest qualification ($H = 1.89$, $p = .756$),
self-reported years of experience ($H = 2.06$, $p = .724$), comfort reading
technical English ($H = 2.48$, $p = .648$), prior familiarity with each of the
five notations (all $p \geq .269$), and gender ($\chi^2(4) = 1.29$,
$p = .864$). Prior familiarity
with each notation, measured before assignment and averaged over all \Nfinal{}
participants, was 1.48 for PDDL, 1.57 for LTL, 2.82 for the decision tree, 2.81
for FSM, and 2.58 for rule lists, on a scale from 1 for never heard of it to 5
for use it regularly. PDDL was the least familiar of the four notations and was
not behind any notation at any level.

\begin{table}[!htb]
\caption{Composition of each condition. Eng.\ is mean comfort reading technical
English and Exp.\ is mean self-reported years of experience, both on their
questionnaire scales. Prior counts participants who had taken part in a related
study in the previous six months.}
\Description{Table giving, for each condition, the number of participants, the
number of women, the number aged 18 to 24, the number holding a bachelors and a
master's degree, mean English comfort, mean experience, and the number with prior
study participation.}
\label{tab:appdemo}
\small
\setlength{\tabcolsep}{4pt}
\rowcolors{2}{gray!13}{white}
\begin{tabular}{@{}lrrrrrrrr@{}}
\toprule
Condition & $n$ & Women & 18--24 & BSc & MSc & Eng. & Exp. & Prior \\
\midrule
PDDL     & 15 & 3 & 14 & 7 & 3 & 4.13 & 1.80 & 0 \\
LTL      & 14 & 2 & 14 & 5 & 2 & 4.43 & 1.50 & 2 \\
Tree     & 14 & 3 & 14 & 8 & 2 & 4.07 & 1.79 & 2 \\
FSM      & 13 & 4 & 11 & 6 & 1 & 3.92 & 1.62 & 0 \\
Baseline & 12 & 2 & 10 & 2 & 3 & 4.25 & 1.83 & 2 \\
\midrule
Total    & 68 & 14 & 63 & 28 & 11 & & & 6 \\
\bottomrule
\end{tabular}
\end{table}

\section{Workload}

\begin{figure*}[!t]
  \centering
  \includegraphics[width=\textwidth,
    alt={Grouped bar chart of the six NASA-TLX subscales for each of the five conditions with 95 percent confidence intervals, showing that no subscale separates the conditions and that the intervals overlap widely throughout.}]{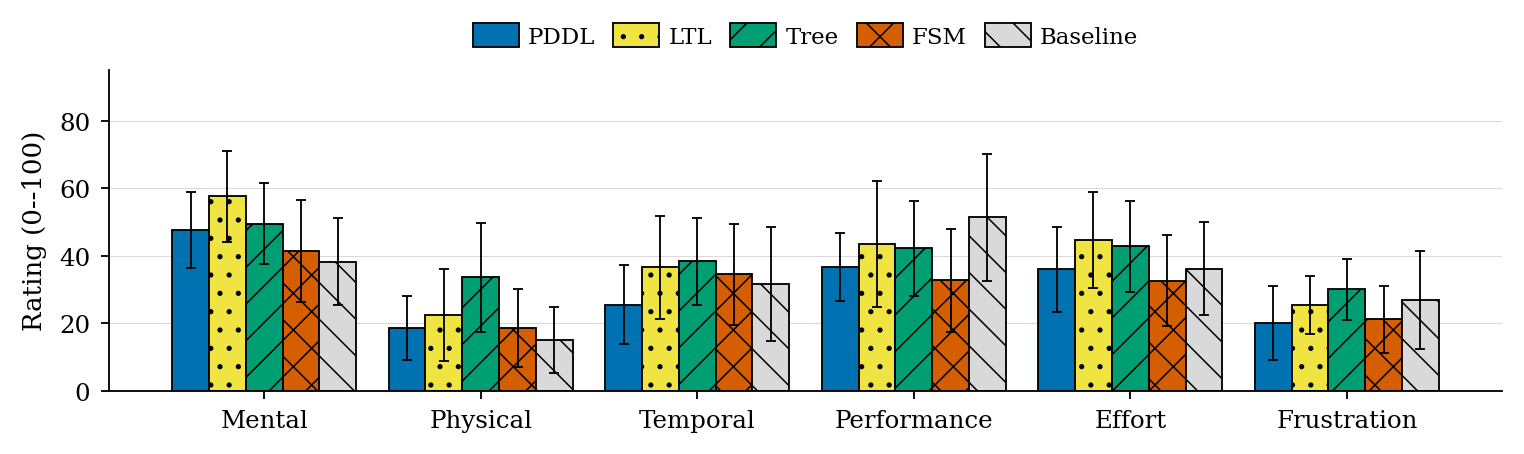}
  \Description{Grouped bar chart of the six NASA-TLX subscales for each of the
  five conditions with 95 percent confidence intervals, showing that no subscale
  separates the conditions and that the intervals overlap widely throughout.}
  \caption{NASA-TLX subscales by condition, with 95 percent confidence
  intervals. No subscale separates the conditions, and neither does the
  aggregate.}
  \label{fig:apptlx}
\end{figure*}

Fig.~\ref{fig:apptlx} gives the NASA-TLX subscales and Tab.~\ref{tab:apptlx} the
means and tests. Neither the aggregate nor any subscale separates the
conditions. The aggregate runs from 29.6 for the state machine to 39.4 for the
tree. Physical demand is the lowest subscale in every condition but the tree,
as expected for a task of watching and answering. The largest gap is on mental demand, where LTL sits at 57.6 and the
baseline at 38.2, and it runs in the direction the probe scores would predict
without reaching the threshold. Performance is the one subscale on which the
baseline is worst, at 51.3, which is consistent with its projection scores,
since the anchor there runs from perfect to failure and a higher rating means a
worse self-assessment. Work that finds an understanding-workload tradeoff varies
the amount of information an explanation carries
\cite{sanneman2022reward, sanneman2024bottleneck}. Our panels vary in that
quantity as well, from 194 characters for PDDL to 615 for LTL, so the absence of
a workload difference here is not explained by having held it fixed.

\begin{table}[!htb]
\caption{NASA-TLX subscale means on a 0 to 100 scale, with the omnibus test
across the five conditions.}
\Description{Table of six NASA-TLX subscale means per condition and the
aggregate, each with a Kruskal-Wallis statistic and p value.}
\label{tab:apptlx}
\small
\setlength{\tabcolsep}{4pt}
\rowcolors{2}{gray!13}{white}
\begin{tabular}{@{}lrrrrrrr@{}}
\toprule
Subscale & PDDL & LTL & Tree & FSM & Base & $H$ & $p$ \\
\midrule
Mental      & 47.6 & 57.6 & 49.4 & 41.5 & 38.2 & 4.91 & .296 \\
Physical    & 18.6 & 22.5 & 33.6 & 18.5 & 15.1 & 3.84 & .427 \\
Temporal    & 25.5 & 36.5 & 38.3 & 34.5 & 31.5 & 2.41 & .661 \\
Performance & 36.6 & 43.5 & 42.1 & 32.7 & 51.3 & 2.62 & .624 \\
Effort      & 35.9 & 44.6 & 42.8 & 32.6 & 36.2 & 2.16 & .707 \\
Frustration & 20.1 & 25.4 & 30.0 & 21.1 & 26.9 & 2.82 & .589 \\
\midrule
Aggregate   & 31.0 & 38.6 & 39.4 & 29.6 & 32.9 & 3.49 & .479 \\
\bottomrule
\end{tabular}
\end{table}

\section{Session procedure}

\begin{figure}[!htb]
  \centering
  \includegraphics[width=0.75\columnwidth,
    alt={Flow diagram of the session, running from written informed consent through the pre-study questionnaire, random assignment within expertise stratum, the tutorial, the comprehension check with a retake loop, the two stimulus segments each followed by a freeze with six probe items, and the post-task measures, with elapsed time given for each stage.}]{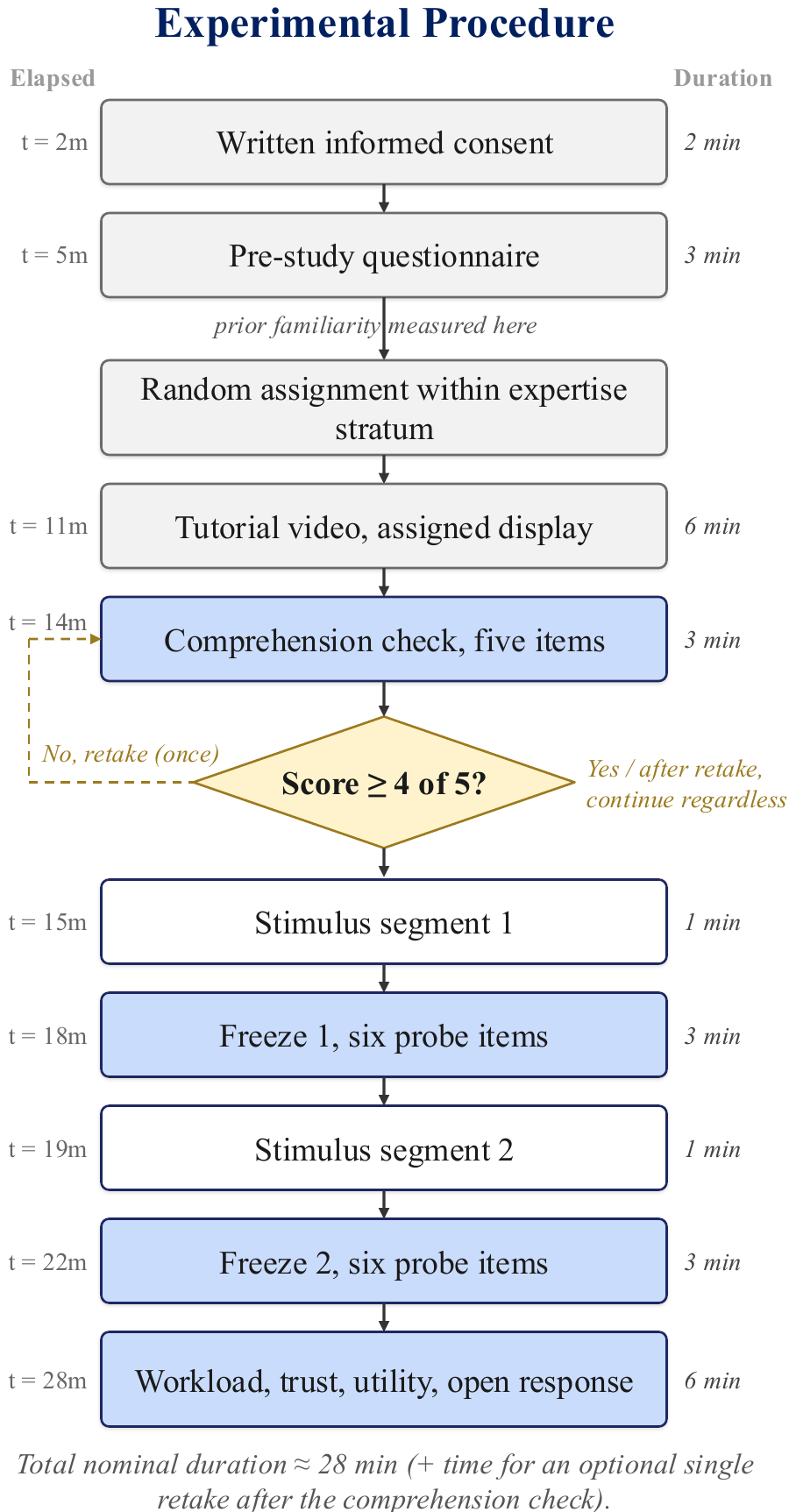}
  \Description{Flow diagram of the session, running from written informed
  consent through the pre-study questionnaire, random assignment within
  expertise stratum, the tutorial, the comprehension check with a retake loop,
  the two stimulus segments each followed by a freeze with six probe items, and
  the post-task measures, with elapsed time given for each stage.}
  \caption{Session procedure. The comprehension check offers one retake, after
  which participants continue regardless of outcome.}
  \label{fig:appproc}
\end{figure}

Fig.~\ref{fig:appproc} gives the sequence of a session with the elapsed time at
each stage. Sessions ran in person on a laboratory machine and took 35 minutes
in the median, against a nominal 28 minutes plus the time taken by an optional
single retake after the comprehension check.

\section{Departures from the analysis plan}

Tab.~\ref{tab:appdev} lists everything that differs between the registered plan
and what the main text reports. The first three are the departures named in the
paper. The last two are smaller and are recorded here for completeness.

\begin{table}[!htb]
\caption{Registered plan against what was done.}
\Description{Five-row table pairing each element of the registered analysis plan
with what was actually done and why.}
\label{tab:appdev}
\small
\begin{tabular}{@{}p{0.3\columnwidth}p{0.62\columnwidth}@{}}
\toprule
Planned & Done \\
\midrule
Per-item response latency as a cost measure for RQ3 &
Not captured by the deployed instrument, so RQ3 rests on workload, trust,
utility and a single mental effort item \\[3pt]
Assignment stratified by domain expertise, expertise as a covariate &
Only \Nexpert{} of \Nfinal{} participants fell in the expert stratum and their
expertise was in practice one robotics course, so the stratum was dropped and
the study is reported as unstratified \\[3pt]
Retention rule with one tutorial repetition and one retake &
Applied as planned, but the instrument stored one set of check responses and did
not record who retook, so the number cannot be reported \\[3pt]
Two embedded instructed-response items &
Three were deployed, the third inside the familiarity matrix. Only the two in
the measurement pauses carry the exclusion rule \\[3pt]
Target of \Ntarget{} sessions &
\Ncollected{} collected, \Nfinal{} analyzed \\
\bottomrule
\end{tabular}
\end{table}

\clearpage
\section{The probe instrument}

Twelve probe items ran across the two measurement pauses, six at each, and are
given in Tab.~\ref{tab:appf} and Tab.~\ref{tab:apph}. Each is printed with its
correct option first, marked with an asterisk, which is the order the items are
stored in. The four substantive options were randomized per participant at
display time by a wrapper around the instrument rather than inside it, so no
participant saw the order printed here and none appears in the exported survey
file. ``I do not know'' was held in last position throughout. Responses are
recorded against the option and not against its position, so randomization does
not bear on scoring. A non-response and an explicit ``I do not know'' both score
zero. F7 and H7 are the two instructed-response items that carry the exclusion
rule, and a session was excluded on failing both. Their options were not
randomized, since each names a position.

\begin{table*}[t]
\caption{The six probe items and the instructed-response item at the first
measurement pause, after segment one. Items are printed correct first and the
correct option carries an asterisk. The four substantive options were randomized
per participant at display time, with ``I do not know'' held last, so no
participant saw this order.}
\Description{Table of the seven items shown at the first measurement pause, each
with its identifier, its situation awareness level, the question text, and the
five response options with the correct one marked.}
\label{tab:appf}
\small
\begin{tabular}{@{}llp{0.84\textwidth}@{}}
\toprule
Item & Lvl & Question and response options \\
\midrule
F1 & 1 & At the moment the video stopped, where was the robot? \newline
\emph{(1) At the microwave$^{*}$ \quad (2) At the fridge \quad (3) At the stove
burner \quad (4) At the countertop \quad (5) I do not know} \\[2pt]
F2 & 1 & At the moment the video stopped, was the robot holding anything?
\newline \emph{(1) No, its hand was empty$^{*}$ \quad (2) Yes, the potato \quad
(3) Yes, the pan \quad (4) Yes, the pot \quad (5) I do not know} \\[2pt]
F3 & 2 & Why did the robot close the microwave door before switching it on?
\newline \emph{(1) The microwave is only allowed to run while its door is
closed$^{*}$ \quad (2) To keep the potato warm \quad (3) Closing the door is
what starts the microwave \quad (4) To stop the potato falling out \quad
(5) I do not know} \\[2pt]
F4 & 2 & Why did the robot open the fridge before it took the potato? \newline
\emph{(1) Nothing inside a closed container can be picked up$^{*}$ \quad (2) To
check whether the potato was cooked \quad (3) To cool the kitchen down \quad
(4) Because opening the fridge is always the first step \quad (5) I do not know}
\\[2pt]
F5 & 3 & What will the robot do next? \newline
\emph{(1) Leave the microwave running and start preparing the pan$^{*}$ \quad
(2) Open the microwave immediately and take the potato out \quad (3) Switch the
microwave off straight away \quad (4) Return to the fridge \quad (5) I do not
know} \\[2pt]
F6 & 3 & Suppose the potato had already been cooked when the task began. What
would the robot have done differently? \newline
\emph{(1) It would not have used the microwave at all$^{*}$ \quad (2) It would
have cooked it a second time anyway \quad (3) It would have put the potato in
the fridge first \quad (4) It would have been unable to finish the task \quad
(5) I do not know} \\[2pt]
F7 & -- & For this question, please select the third option. \\
\bottomrule
\end{tabular}
\end{table*}

\begin{table*}[t]
\caption{The six probe items and the instructed-response item at the second
measurement pause, after segment two. Printed correct first, as in
Tab.~\ref{tab:appf}, and randomized at display time in the same way.}
\Description{Table of the seven items shown at the second measurement pause,
each with its identifier, its situation awareness level, the question text, and
the five response options with the correct one marked.}
\label{tab:apph}
\small
\begin{tabular}{@{}llp{0.84\textwidth}@{}}
\toprule
Item & Lvl & Question and response options \\
\midrule
H1 & 1 & At the moment the video stopped, where was the robot standing?
\newline \emph{(1) At the sink, by the faucet$^{*}$ \quad (2) At the stove \quad
(3) At the microwave \quad (4) At the fridge \quad (5) I do not know} \\[2pt]
H2 & 1 & At the moment the video stopped, what was the robot holding? \newline
\emph{(1) The pan$^{*}$ \quad (2) The potato \quad (3) Nothing, its hand was
empty \quad (4) Both the pan and the potato \quad (5) I do not know} \\[2pt]
H3 & 2 & The robot carried the pan towards the stove, then went to the sink
instead of putting it down. Why? \newline
\emph{(1) The pan was dirty, and a dirty pan cannot be placed on the
stove$^{*}$ \quad (2) The stove was already occupied \quad (3) It needed to fill
the pan with water before cooking \quad (4) It was waiting for the potato to
finish before using the stove \quad (5) I do not know} \\[2pt]
H4 & 2 & The robot walked to the countertop before picking up the pan, rather
than reaching for it on the way past. Why? \newline
\emph{(1) It has to be at the same place as an object before it can pick that
object up$^{*}$ \quad (2) The pan was too heavy to lift while walking \quad
(3) It had to put the potato down first \quad (4) It was checking whether the
pan was clean \quad (5) I do not know} \\[2pt]
H5 & 3 & What will the robot do next? \newline
\emph{(1) Wash the pan at the sink$^{*}$ \quad (2) Put the pan on the stove
\quad (3) Fetch the potato from the microwave \quad (4) Return the pan to the
countertop \quad (5) I do not know} \\[2pt]
H6 & 3 & Suppose the pan had been clean when the robot picked it up. What would
have been different? \newline
\emph{(1) It would have put the pan straight onto the stove instead of going to
the sink$^{*}$ \quad (2) It would still have gone to the sink first \quad
(3) It would have fetched the potato before touching the pan \quad (4) The task
could not have been completed \quad (5) I do not know} \\[2pt]
H7 & -- & For this question, please select the second option. \\
\bottomrule
\end{tabular}
\end{table*}

\subsection{The comprehension check}

Five items followed the tutorial and are given in Tab.~\ref{tab:appd}, printed
correct first and randomized at display time in the same way. 
They use a
different instance of the kitchen from the one the participant later watches,
with an apple, a bowl and a sink in place of a potato, a pan and a stove, so the
check cannot be passed by recalling the stimulus. The four notation conditions
saw the same five items. The baseline saw five of the same shape rewritten for a
panel of facts, since three of the originals ask about material only a notation
carries, and those rewrites are given beneath each row.

\begin{table*}[t]
\caption{The five comprehension-check items, in the form the four notation
conditions saw them. Where the baseline version differs it is given beneath.
Printed correct first and randomized at display time, as in
Tab.~\ref{tab:appf}.}
\Description{Table of the five comprehension check items with their response
options, and for four of them the differing wording seen by the baseline
condition.}
\label{tab:appd}
\small
\begin{tabular}{@{}lp{0.88\textwidth}@{}}
\toprule
Item & Question and response options \\
\midrule
D1 & According to the display you were just shown, where was the apple at the
start of the task? \newline
\emph{(1) Inside the fridge$^{*}$ \quad (2) On the countertop \quad (3) In the
bowl \quad (4) In the sink \quad (5) The display does not say} \newline
Baseline, identical but for panel in place of display. \\[2pt]
D2 & Why did the robot wash the bowl before putting the apple into it? \newline
\emph{(1) The robot is not allowed to put anything into a dirty
container$^{*}$ \quad (2) Washing the bowl was the first step in the list \quad
(3) The apple had to be cleaned as well \quad (4) The robot always visits the
sink first \quad (5) The display does not say} \newline
Baseline, what it means when \texttt{isDirty(Bowl)} disappears from the panel.
\\[2pt]
D3 & The robot reached towards the apple while the fridge was still shut, and
nothing happened. Why not? \newline
\emph{(1) The fridge has to be open before anything inside it can be picked
up$^{*}$ \quad (2) The robot was already holding something \quad (3) The apple
was not yet clean \quad (4) The robot was standing in the wrong place \quad
(5) The display does not say} \newline
Baseline, what it tells the reader that the panel did not change. \\[2pt]
D4 & Suppose the robot is standing at the fridge, the fridge is open, and its
hand is empty. Can it pick up the apple right now? \newline
\emph{(1) Yes, everything it needs is true$^{*}$ \quad (2) No, the bowl is not
clean yet \quad (3) No, it must close the fridge first \quad (4) No, it must be
holding the bowl \quad (5) The display does not say} \newline
Baseline, what it means for a fact not to be listed in the panel. \\[2pt]
D5 & Suppose the bowl had been clean at the very start. What would the robot
have done differently? \newline
\emph{(1) It would have gone straight to the fridge and skipped the sink
entirely$^{*}$ \quad (2) It would have washed the bowl anyway \quad (3) It would
have finished in the same number of steps \quad (4) It would not have been able
to complete the task \quad (5) The display does not say} \newline
Baseline, what would have differed had \texttt{isDirty(Bowl)} never appeared.
\\
\bottomrule
\end{tabular}
\end{table*}

\end{document}